\documentclass{article}

\PassOptionsToPackage{table,dvipsnames}{xcolor}

\usepackage{microtype}
\usepackage{graphicx}
\usepackage{subcaption}
\usepackage{booktabs} 
\usepackage{multirow}
\usepackage{colortbl}  
\usepackage{xspace}

\usepackage{hyperref}

\usepackage[preprint]{icml2027}    

\usepackage{amsmath}
\usepackage{amssymb}
\usepackage{mathtools}
\usepackage{amsthm}

\usepackage[capitalize,noabbrev]{cleveref}

\usepackage[shortlabels,inline]{enumitem}
\setlist[itemize]{noitemsep,leftmargin=*,topsep=0em}
\setlist[enumerate]{noitemsep,leftmargin=*,topsep=0em}

\definecolor{linkblue}{rgb}{0.21,0.49,0.74}
\hypersetup{colorlinks=true,allcolors=linkblue,breaklinks=true}

\makeatletter
\DeclareRobustCommand\onedot{\futurelet\@let@token\@onedot}
\def\@onedot{\ifx\@let@token.\else.\null\fi\xspace}

\makeatother

\definecolor{noteBlue}{HTML}{315C8C}
\definecolor{noteRose}{HTML}{93465C}

\definecolor{tabgood}{RGB}{46,139,87}      
\definecolor{tablowblue}{RGB}{156,210,210} 
\definecolor{tableblue}{HTML}{6DA9DE}
\newcommand{\heat}[2]{\cellcolor{tablowblue!\fpeval{min(100,round(#1*100/55))}!white}#2}

\DeclareMathOperator{\softmax}{softmax}
\DeclareMathOperator{\Attn}{Attn}

\icmltitlerunning{WAMU: Understanding How World Action Models Use Video Representations to Generalize}

\begin{document}

\twocolumn[
  \icmltitle{WAMU: Understanding How World Action Models \\ Use Video Representations to Generalize}


  \begin{icmlauthorlist}
    \icmlauthor{Lishan Yang}{inst1}
    \icmlauthor{Ruibiao Zhu}{inst2}
    \icmlauthor{King Hong Wang}{inst1}
    \icmlauthor{Chang Dong}{inst1}
    \icmlauthor{Xiulin Cui}{inst3}
    \icmlauthor{Lingqiao Liu}{inst1}
    \icmlauthor{Feras Dayoub}{inst1}
  \end{icmlauthorlist}

  \icmlaffiliation{inst1}{Adelaide University, Adelaide, Australia}
  \icmlaffiliation{inst2}{Australian National University, Canberra, Australia}
  \icmlaffiliation{inst3}{Shanghai Jiao Tong University, Shanghai, China}

  \icmlcorrespondingauthor{Lishan Yang}{lishan.yang@adelaide.edu.au}
  \icmlcorrespondingauthor{Feras Dayoub}{feras.dayoub@adelaide.edu.au}

  \icmlkeywords{World Action Models, Video Generation, Robot Learning, Generalization}

  \vskip 0.3in
]

\printAffiliationsAndNotice{}  

\begin{abstract}
World Action Models (WAMs) build on pretrained video generators to support robot control under visual distribution shifts. 
Yet WAMs with similar in-distribution success can differ substantially out of distribution (OOD), raising the question of whether this gap stems from the information encoded in the video stream or from how the action stream uses it. 
We present WAMU, a controlled study of nine WAM variants that vary in video–action coupling and pretraining while sharing the same post-trained data and training protocol. The variants span cross-attention and self-attention couplings and include models with and without robot and human video pretraining. Across variants, geometry, motion, and task semantics are similarly decodable from the video stream despite substantial differences in OOD success. 
Coupling ablations reveal that self-attention is sensitive to detaching action gradients from the video keys and values, while combining a shared softmax with reuse of the video expert's key and value projections raises cross-attention OOD success from 4.84\% to 12.8\%, approaching the 14.1\% of Self-Attention. 
Analyses of action-to-video attention further show that models with stronger OOD performance attend more to the robot and other moving objects. These findings motivate Action Attention Dispersion (AAD), a metric computed from a single forward pass that tracks OOD success within each coupling family without requiring policy rollouts. 
We further validate our hypothesis through real-world experiments conducted at the conclusion of our study.

\end{abstract}
\section{Introduction}
\label{sec:intro}

Video generation models are increasingly used as the backbone of world action models~\citep{motus,kim2026cosmospolicy,li2026lingbotva,nvidia2025cosmos, self_improve_ver}.
A model that can predict how a scene evolves must capture objects, geometry and the consequences of motion, and the hope is that this knowledge lets a policy act in scenes it has never seen.
World Action Models (WAMs) make this bet explicit: a single network, initialised from a large video diffusion model, denoises the future frames together with the action chunk that produces them~\citep{li2025uva,jang2025dreamgen,openwam}.
If knowledge about video transfers to control, the benefit should appear where policies usually fail: out of distribution (OOD), under unseen textures, lighting and clutter.

How the video and action pathways should be coupled, however, is still open.
Some WAMs let video and action tokens share a single attention operation---an approach we call \emph{joint self-attention}, shortened to \emph{self-attention} throughout this paper~\citep{guo2024pad,zhu2025uwm,motus, uniwam}. Others give the action module its own cross-attention into the video model~\citep{liao2025genie,mimicvideo,ma2026dit4dit}, or keep the two streams apart at test time~\citep{unipi,mimicvideo}.
Existing comparisons, including the controlled study of OpenWAM~\citep{openwam}, judge these choices by in-distribution (ID) success, which says little about them.
Many benchmarks are close to saturation in distribution, and a model can succeed there by fitting the training scenes rather than by using what its video backbone knows.
An architecture that is strong in distribution is therefore not necessarily strong out of distribution~\citep{yuan2026fastwam}, and architectures with similar ID success can differ widely OOD~\citep{xpolicylab}.
In the OpenWAM variants we study, ID success on RoboTwin~2.0~\citep{chen2025robotwin2} falls into two tiers only four points apart (87\% and 82\%), whereas OOD success on its randomized split ranges around 26.0\% to 5.0\%.

The reasons why some WAMs generalize and others do not have been sought in what the model lacks.
One line of work argues that action training erodes the priors of the video model, as the backbone adapts to serve action prediction~\citep{understanding_mitigate_vag}.
Another attributes OOD generalization to the encoding of future frames~\citep{what_matters_ood}; it asks what information the WAM is given, whereas we ask how the information it already has is used.
WorldBridge~\citep{cen2026worldbridge} shows that, once a model is well trained in distribution, adding a small amount of OOD video to the video backbone, without any action supervision, raises OOD success substantially.
Close to our question, \citep{what_visual_repr_need} ablates the visual encoder to ask which representations suit WAMs, and finds that token concatenation works best, 
leaving open why this mechanism helps the action stream exploit visual features under distribution shifts. 
These results admit two explanations: the video representation may lack what control needs (representation quality), or it may contain it while the action stream fails to use it (representation use).
The two call for different remedies, better video backbones or better ways for the policy to read them, and end-to-end success cannot tell them apart.

Results such as RegisterWAM~\citep{registeracting} and others~\citep{causalwam,bridgewam} suggest that the choice of encoder, or of the visual modalities injected into it, matters less than whether useful information reaches the policy. 
This points to the representation that the world model itself shapes, and to how the action stream uses it.
Two observations make the question concrete.
First, coupling architectures that all see future frames differ widely in OOD success, so access to the future alone does not explain generalization.
Second, pretrained WAMs outperform un-pretrained ones in almost every OOD scene.
We use both as controlled contrasts. 
We study both contrasts on the same checkpoints and separate \emph{representation quality}, what probes can decode from the video stream, from \emph{representation use}, how the action stream reads it.
Our models share training data and video backbone, and differ either in the coupling or in pretraining (none, robot videos, or robot and human videos).
We probe the frozen video tokens for depth, segmentation, 3D flow, point tracks and task identity, intervene on the coupling one component at a time, and analyse what the action stream reads with read subspaces and cross-model stitching.

Representation quality does not explain the gap (\cref{sec:repr_probe}). 
Across both architectures and pretraining settings, we observe a counterintuitive pattern: better representations do not lead to better OOD success. Cross-Attention matches or exceeds Self-Attention on most probes, yet succeeds about three times less often OOD. Pretraining nearly doubles OOD success while leaving the probe results almost unchanged. 
Blocking action-loss gradients to the video features removes most of Self-Attention's OOD advantage even though the action stream can still attend to future video tokens (\cref{sec:reliance}). 
Pretraining broadens the subspace from which the action stream extracts visual information and shifts its spatial attention toward the robot and other moving objects (\cref{sec:read_for_action}). 
Building on these findings, we propose Action Attention Dispersion (AAD), the normalised entropy of action-to-video attention, which needs neither rollouts nor interventions (\cref{sec:aad}). Within each coupling family it orders the models exactly by OOD success, and across all models it correlates strongly with OOD success. 
\noindent In summary, our contributions are:
\begin{itemize}
\item A controlled study that distinguishes what WAMs encode in video from how they use it for OOD control.

\item Interventions showing how action gradients shape visual readout and pretraining teaches the action stream how to read.

\item 
We propose Action Attention Dispersion (AAD), a rollout-free metric that serves as an indicator of OOD success within coupling families, and further examine it on real-world tasks.
\end{itemize}


\section{Related work}
\label{sec:related}

\noindent \textbf{World action models.} 
Video generation models have entered robot learning both as world models~\citep{bruce2024genie,nvidia2025cosmos} and as policy backbones.
Early methods keep prediction and control apart: they generate future frames and infer actions with an inverse-dynamics model~\citep{unipi,jang2025dreamgen}, or feed the features of a video predictor to a separate policy~\citep{hu2025vpp}. 
Causal models predict future frames and actions in one autoregressive network~\citep{wu2024gr1,li2026lingbotva}, and world action models (WAMs) denoise the two jointly in one diffusion model, usually initialised from a pretrained video generator. 
Joint-prediction WAMs differ mainly in how the action pathway reaches the video model (\cref{sec:prelim}).
In \emph{self-attention} designs, video and action tokens share one attention, either in a single transformer~\citep{guo2024pad,zhu2025uwm,li2025uva,ye2026dreamzero,kim2026cosmospolicy} or in a Mixture-of-Transformers with separate weights per modality~\citep{motus,li2026lingbotva}.
Fast-WAM~\citep{yuan2026fastwam} further blocks attention between action tokens and future video tokens, so the action stream sees only the clean current frame and video generation can be skipped at test time.
In \emph{cross-attention} designs, a separate action module queries the features of the video model~\citep{liao2025genie,mimicvideo,ma2026dit4dit}.
OpenWAM~\citep{openwam} compares generation orders and attention masks within a common framework, evaluating both policy success and video dynamics prediction.
These comparisons judge a coupling by its success; we investigate whether a success gap comes from what the video representation contains or from how the action stream uses it.

\vspace{0.25mm}
\noindent\textbf{Out-of-distribution generalization of WAMs.} 
A video backbone pretrained at scale should help a WAM in unseen scenes. An architecture that is strong in distribution need not be strong out of distribution~\citep{yuan2026fastwam}, and architectures with similar ID success can differ widely OOD~\citep{4dwam,prismwam,picawam,ewam}. 
Existing explanations look for what the model lacks. 
Action training may erode the priors of the video backbone~\citep{understanding_mitigate_vag},
the encoding of future frames matters for OOD generalization~\citep{what_matters_ood},
and adding a small amount of action-free OOD video to a well-trained model raises OOD success substantially~\citep{cen2026worldbridge}.
Other works change what the policy receives, through the choice of visual encoder~\citep{what_visual_repr_need}, spatiotemporal cues~\citep{4dwam}, or what information reaches the action expert~\citep{causalwam,bridgewam}.
These studies vary the information a WAM is given; we keep it fixed and ask how the information the model already has is used.

\vspace{0.25mm}
\noindent\textbf{Representation quality versus use.} 
WAMs assume that the video backbone already encodes what control needs, and generative backbones do encode a great deal: they solve many vision tasks without task-specific training~\citep{wiedemer2025zeroshot} and can be turned into feed-forward models for depth, normals, segmentation and keypoints~\citep{wang2026genception,wang2026thfm,gabeur2026visionbanana}.
How readily this information can be decoded depends on network depth and noise level~\citep{gen4u}. 
That a representation contains information, however, does not mean a downstream model uses it.
High probe accuracy can reflect the probe's ability to learn the task rather than information encoded in the representation~\citep{hewitt2019designing}. In language models, a property can be linearly decodable yet play no role in the model's predictions~\citep{ravichander2021probing,elazar2021amnesic}.
For pretrained visual encoders in manipulation, standard measures of representation quality predict OOD success poorly, whereas the emergent segmentation in the encoder's attention predicts it well~\citep{burns2023makes}. 
We bring this distinction to WAMs, where the representation is co-trained with the policy rather than frozen, and measure quality and use on the same checkpoints.
\section{Preliminaries}
\label{sec:prelim} 
We use the original OpenWAM checkpoints for Self-Attention and the pretrained models and train all remaining variants in Table~\ref{tab:8_archs_wams} using OpenWAM's RoboTwin2.0 Clean2Rand training settings~\citep{openwam}. All training configurations are shown in Appendix~\ref{sec:supp_impl}.
\begin{figure}[t]
\centering
\includegraphics[width=\linewidth]{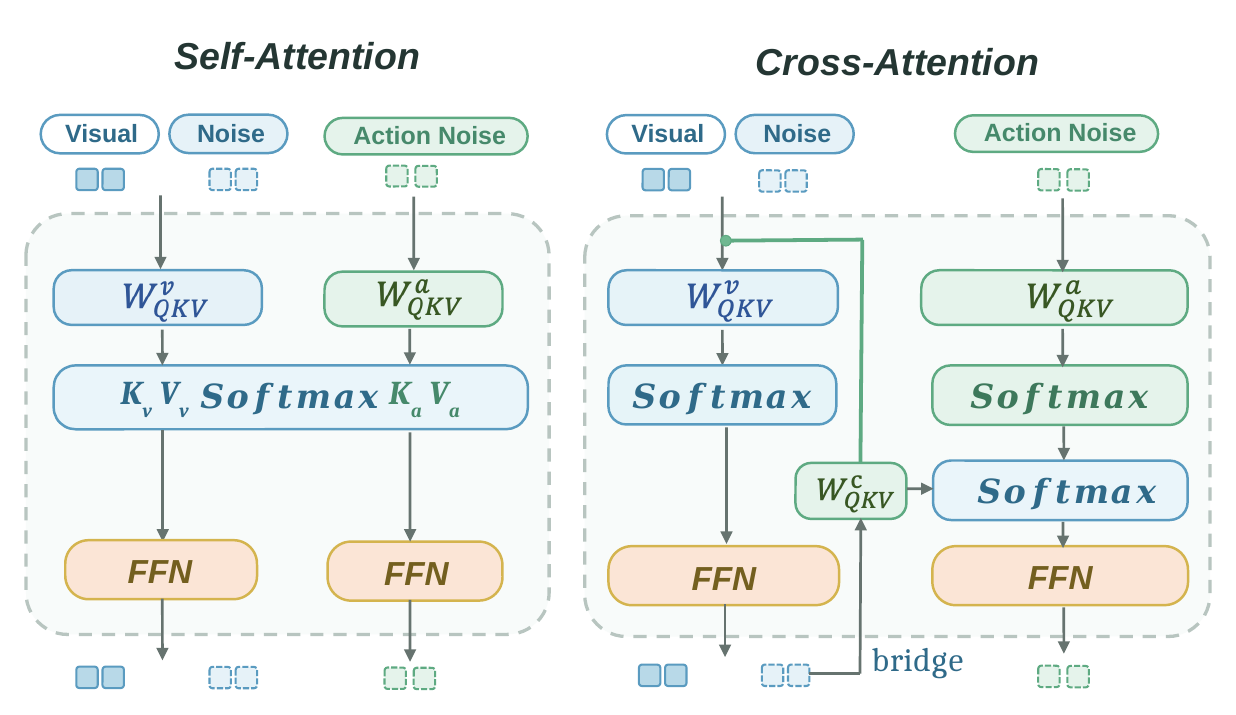}
\caption{\textbf{Two ways to couple the video and action streams}, shown for one paired layer $\ell$ (text cross-attention, timestep modulation and normalisation omitted). Video and action token flow through a single Transformer layer with self-attention (left) and cross-attention (right). 
Green marks the action-loss gradient path into the video stream. The two couplings differ in softmax normalization, key/value projections, and gradient paths.}
\label{fig:diff_sa_va}
\end{figure}

\begin{table}[t]
\centering
\footnotesize
\setlength{\tabcolsep}{2.4pt}
\caption{\textbf{Coupling configurations and success rates of the WAM variants studied.}
\emph{Softmax} indicates whether video and action keys share one softmax;
\emph{$K,V$ from} identifies the stream whose projections produce the keys and values read by action queries;
\emph{$\mathcal{L}_a$ updates} lists additional non-video parameters updated by the action loss. 
Bridge means an MLP for simple projection. $W_{QKV}$ represents additional KV projection.
The pretrained row is Robot+Human-Pretrained; Robot-Pretrained is presented at Table~\ref{tab:repr_pretrain}. 
}
\label{tab:8_archs_wams}
\begin{tabular}{@{}lcccrr@{}}
\toprule
 & \multicolumn{3}{c}{Coupling} & \multicolumn{2}{c}{Success (\%)} \\
\cmidrule(lr){2-4}\cmidrule(l){5-6}
Model & Softmax & \begin{tabular}[b]{@{}c@{}}$K,V$\\from\end{tabular} & \begin{tabular}[b]{@{}c@{}}$\mathcal{L}_a$\\updates\end{tabular} & ID & OOD \\
\midrule
\textbf{Cross-Attention}        & separate & action & bridge + $W_{KV}$ & 82.1 & 4.84 \\
Detached gradient      & separate & action & none            & 83.0 & 4.56 \\
Unified softmax (a)        & joint    & action & bridge + $W_{KV}$ & 82.3 & 4.64 \\
Shared $K,V$ (b) & separate & video  & none            & 84.3 & 5.32 \\
Ablation (a) + (b) & joint & video  & bridge     & 86.7 & 12.8 \\

\midrule
  \textbf{Self-Attention}        & joint    & video & none            & 87.0 & 14.1 \\
Detached gradient      & joint    & video  & none            & 82.5 & 5.82 \\
Pretrained & joint    & video  & none            & 87.4 & 26.0 \\
\bottomrule
\end{tabular}
\end{table}

\begin{figure*}[t]
    \centering
    \includegraphics[width=0.9\linewidth]{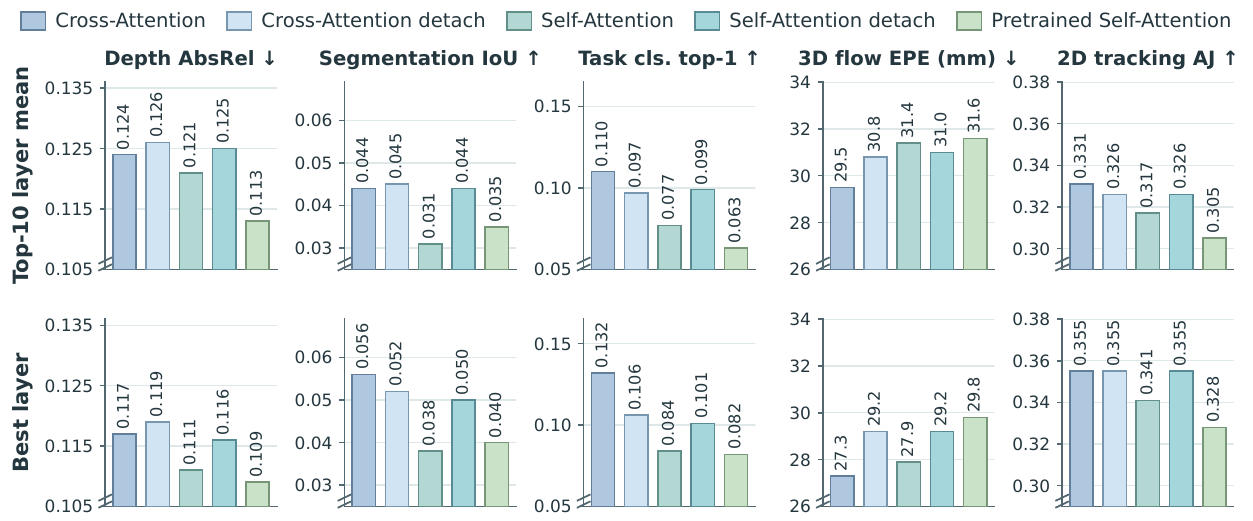}
    \caption{\textbf{Video representation probes across five WAMs} on randomized RoboTwin~2.0 (\cref{sec:repr_probe}) averaged by 3 random seeds.
    Columns show the five probe tasks; the top row reports the mean over the ten best-performing layers for each metric, and the bottom row reports the best single layer. Five colors demonstrate five models. Arrows' direction indicate whether higher or lower scores are better. 
    }
    \label{fig:rand_probe_exp}
\end{figure*}

\vspace{1mm}
\noindent \textbf{World action models.}
A visuomotor policy maps the current observation $o_t$ (multi-view RGB), a language instruction $l$ and the proprioceptive state $s_t$ to an action chunk $\mathbf{a}=a_{t:t+H-1}$.
A world action model (WAM) additionally predicts how the scene will evolve while the chunk is executed.
Let $\mathcal{E}$ be a frozen video VAE, $\mathbf{z}_0=\mathcal{E}(o_t)$ the clean latent of the current frame and $\mathbf{z}=\mathcal{E}(o_{t+1:t+T})$ the latents of the future frames.
A WAM is a single network $f_\theta$ that models the joint conditional $p_\theta(\mathbf{z},\mathbf{a}\mid\mathbf{z}_0,l,s_t)$ and is trained with flow matching on both modalities~\citep{openwam}.
With the interpolants $\mathbf{z}^{\tau_v}=\tau_v\mathbf{z}+(1-\tau_v)\boldsymbol{\epsilon}_v$ and $\mathbf{a}^{\tau_a}=\tau_a\mathbf{a}+(1-\tau_a)\boldsymbol{\epsilon}_a$, where $\boldsymbol{\epsilon}_v,\boldsymbol{\epsilon}_a\sim\mathcal{N}(\mathbf{0},\mathbf{I})$ and the timesteps $\tau_v,\tau_a\in[0,1]$ are sampled independently, the network predicts both velocities in one forward pass, $(\hat{\mathbf{u}}_v,\hat{\mathbf{u}}_a)=f_\theta(\mathbf{z}^{\tau_v},\mathbf{a}^{\tau_a},\tau_v,\tau_a\mid\mathbf{z}_0,l,s_t)$, and is trained with
\begin{equation}
\mathcal{L}
=\underbrace{\lambda_v\,\mathbb{E}\big\|\hat{\mathbf{u}}_v-(\mathbf{z}-\boldsymbol{\epsilon}_v)\big\|^2}_{\mathcal{L}_v}
+\underbrace{\lambda_a\,\mathbb{E}\big\|\hat{\mathbf{u}}_a-(\mathbf{a}-\boldsymbol{\epsilon}_a)\big\|^2}_{\mathcal{L}_a},
\label{eq:wam_loss}
\end{equation}
where we omit timestep weighting and padding masks.
The video term $\mathcal{L}_v$ makes the network a video generator and the action term $\mathcal{L}_a$ makes it a policy.
At test time both modalities are denoised jointly from noise and only $\mathbf{a}$ is executed.

We instantiate $f_\theta$ with the dual-stream design of OpenWAM~\citep{openwam}. The baseline models using self-attention and cross-attention are title-cased to Self-Attention and Cross-Attention.
As shown in Figure~\ref{fig:diff_sa_va}, a \emph{video stream} initialised from Wan2.2-TI2V-5B~\citep{wan2025}, processes the video tokens $H_v^\ell\in\mathbb{R}^{N_v\times d_v}$ (the clean tokens of $\mathbf{z}_0$ and the noisy tokens of $\mathbf{z}^{\tau_v}$), and a narrower \emph{action stream} with its own weights processes the action tokens $H_a^\ell\in\mathbb{R}^{N_a\times d_a}$.
The streams have $L=30$ paired layers.  

\vspace{1mm}
\noindent \textbf{Self-Attention.}
Each stream computes queries, keys and values with its own projections into a shared attention space of width $d$, $Q_m=H_mW_Q^m$, $K_m=H_mW_K^m$, $V_m=H_mW_V^m$ for $m\in\{v,a\}$, and a single attention is computed over the concatenated sequence,
\begin{equation}
\begin{bmatrix}O_v\\ O_a\end{bmatrix}
=\softmax\!\Big(\frac{QK^{\top}}{\sqrt{d}}+\log M\Big)V,
\label{eq:jsa}
\end{equation}
where $Q=[Q_v;Q_a]$, $K=[K_v;K_a]$ and $V=[V_v;V_a]$ stack the video and action tokens.
Each output returns to its own stream, $H_m\leftarrow H_m+O_mW_O^m$.
The binary mask
\begin{equation}
M=\begin{bmatrix}M_{v\leftarrow v} & M_{v\leftarrow a}\\ M_{a\leftarrow v} & M_{a\leftarrow a}\end{bmatrix}
\label{eq:mask}
\end{equation}
decides which tokens a query may attend to. $M_{v\leftarrow v}$ is causal over frames and $M_{a\leftarrow a}$ is full.
In all self-attention models of this paper, actions read video and video never reads actions ($M_{a\leftarrow v}=\mathbf{1}$, $M_{v\leftarrow a}=\mathbf{0}$). 


\vspace{1mm}
\noindent \textbf{Cross-Attention.}
In cross-attention, the video stream attends only to itself, $O_v=\Attn(Q_v,K_v,V_v)$, as in the pretrained generator, so actions never influence video tokens in the forward pass.
The action stream first attends to itself and then reads the video stream through an extra cross-attention block with its own projections:
\begin{align}
H_a &\leftarrow H_a+\Attn(Q_a,K_a,V_a)\,W_O^a, \label{eq:ca_self}\\
H_a &\leftarrow H_a+\Attn\big(H_aW_Q^c,\;H_vW_K^c,\;H_vW_V^c\big)\,W_O^c. \label{eq:ca}
\end{align}
The projections $W_Q^c,W_K^c,W_V^c,W_O^c$ are newly initialised and belong to the action backbone. 

\vspace{0.5mm}
\noindent \textbf{What separates the two families?}
In both families action tokens read video tokens and never the reverse. 
(i)~\emph{Normalisation.} In self-attention, video and action keys share one softmax, so the share of video information $\gamma_i$ is set per query by competition with the action tokens; in cross-attention, the video token has its own softmax and is added to the residual stream with unit weight.
(ii)~\emph{Projections.} In self-attention, action queries read the video tokens through the keys and values of the video stream, that is, in the attention space of the pretrained generator; in cross-attention, they read them through the new projections $W_K^c,W_V^c$ of the action stream. 
(iii)~\emph{Gradient path.} In self-attention, $\mathcal{L}_a$ updates $W_K^v$ and $W_V^v$ directly, the same parameters that govern video-to-video attention; in cross-attention, it reaches the video stream only through the hidden states $H_v$, and in its detached-gradient variant not at all.
The unified-softmax, shared-$K,V$-projection and detached-gradient variants each change one of these ingredients of cross-attention, and the detached-gradient variant removes the third from self-attention.



\section{Representation quality does not explain the gap}
\label{sec:repr_probe}

We first examine whether better generalization is associated with higher-quality video representations.
Following~\citep{gen4u}, we probe the video stream directly.
We quantify representation quality by the visual information recoverable from frozen video tokens using probes with fixed capacity and training budget, which is a measurement independent of how the action stream reads these tokens. 
\vspace{0.2mm}

\noindent \textbf{Probes experiment settings.} We replay 5,000 episodes from the randomized split of RoboTwin~2.0~\citep{chen2025robotwin2} (100 for each of 50 tasks) in simulation to obtain ground-truth depth, target-object masks, and point displacements. All WAMs are trained on the clean split and therefore have not seen these scenes.
For each model and layer, we train a lightweight probe on the full spatiotemporal token grid using the same five episodes per task across models, then evaluate it on a separate set of episodes from the randomized split. 
A learned query predicts the task; token-wise linear heads predict log-\emph{depth} (AbsRel) and target-object \emph{segmentation} (IoU); a point-conditioned head predicts \emph{3D scene flow} (EPE3D), whose projection gives \emph{2D tracks} (AJ). All scalar results are computed averagely in 3 random seeds.

\subsection{Probes results}
\Cref{fig:rand_probe_exp} reports for five models, the best-layer score and the mean over the ten best layers of each probe. 
%
On four of the five probes (segmentation, task classification, 3D flow and 2D tracking) the two cross-attention models, Cross-Attention and its detached-gradient variant, score at least as well as Self-Attention under Top-10 layer mean value.
Averaged over the ten best layers, for example, their task accuracies are 0.110 and 0.097 against 0.077 for Self-Attention, and their tracking AJ scores are 0.331 and 0.326 against 0.317.
Nevertheless, Self-Attention succeeds three times as often out of distribution (14.1\% against 4.8\% and 4.6\%, Table~\ref{tab:8_archs_wams}).
Robot+Human-Pretrained, which achieves the highest success rate (26.0\%), ties for the lowest task accuracy averaged over the ten best layers (0.063) and performs similarly to Self-Attention on segmentation, flow, and tracking.


Pretraining improves action performance with modest changes in visual representation quality. With the self-attention coupling fixed, OOD success rises from 14.1\% to 23.0\% with robot pretraining and to 26.0\% with robot+human pretraining (\cref{tab:8_archs_wams,tab:repr_pretrain}). At $\sigma_a=0.5$, action NMSE drops from 0.0440 to 0.0094 and 0.0073,
respectively.
Representation quality scores vary little across the three models (\cref{tab:repr_pretrain}). Depth AbsRel decreases from 0.0625 to 0.0608 and 0.0603. Contact accuracy, segmentation IoU, task accuracy, and point-tracking AJ each span at most 0.017 across models. The range is 0.02\,mm for 3D flow error and 0.7\,mm for end-effector position error. 
Overall, the video backbone provides features that support a range of downstream visual tasks. Decoding performance on these tasks remains comparable across models with substantially different OOD success rates.

\begin{table}[t]
  \centering
  \footnotesize
  \setlength{\tabcolsep}{2pt}
  \caption{\textbf{Video representation quality and action performance across three
self-attention models.} Rows report visual readouts, action NMSE, and OOD success; arrows indicate whether higher ($\uparrow$) or lower ($\downarrow$) values are better. Action NMSE is the normalized mean squared flow-matching error for action prediction at $\sigma_a=0.5$. Pretraining substantially improves action performance while visual readout scores remain similar.}
  \label{tab:repr_pretrain}
  \begin{tabular*}{\columnwidth}{@{}l@{\extracolsep{\fill}}ccc@{}}
    \toprule
    Read-out
      & \shortstack{Self-\\Attention}
      & \shortstack{Robot-\\Pretrained}
      & \shortstack{Robot+Human-\\Pretrained} \\
    \midrule
    Contact (acc.)\,$\uparrow$
      & 0.968 & \heat{5}{0.976} & \heat{4}{0.974} \\
    Depth (AbsRel)\,$\downarrow$
      & 0.0625 & \heat{18}{0.0608} & \heat{22}{0.0603} \\
    Segmentation (IoU)\,$\uparrow$
      & \heat{3}{0.623} & \heat{15}{0.635} & \heat{6}{0.629} \\
    3D flow (EPE3D)\,$\downarrow$
      & \heat{2}{7.94} & \heat{1}{7.93} & 7.92 \\
    EE position (mm)\,$\downarrow$
      & 36.0 & \heat{2}{36.2} & \heat{7}{36.7} \\
    Task identity (acc.)\,$\uparrow$
      & \heat{6}{0.813} & 0.806 & \heat{15}{0.823} \\
    Point tracking (AJ)\,$\uparrow$
      & 0.319 & \heat{9}{0.325} & \heat{4}{0.321} \\
    \midrule
    Action NMSE\,$\downarrow$
      & 0.0440 & \heat{30}{0.0094} & \heat{55}{0.0073} \\
    OOD success (\%)\,$\uparrow$
      & 14.1 & \heat{37}{23.0} & \heat{39}{26.0} \\
    \bottomrule
  \end{tabular*}
\end{table}

Across both coupling and pretraining, the information recoverable by these probes does not explain the differences in WAM generalization. We therefore turn from the information encoded in the video stream to how the action stream uses it.

\subsection{Which part of the coupling matters}
\label{sec:reliance}
Given the comparable information recoverable from the video representations, we next examine whether the gap between Self-Attention and Cross-Attention arises from how the action stream accesses them.
The two families differ in normalisation, projections, and gradient paths (\cref{sec:prelim}). 
Neither sharing the softmax over video and action keys (4.64\% OOD success) nor reading through the video stream's own keys and values (5.32\%) brings a cross-attention model close to Self-Attention (14.1\%), and detaching the video features from the action loss leaves Cross-Attention performance essentially unchanged (4.56\% against 4.84\%). 
In Self-Attention, by contrast, detaching the video keys and values that the action queries read removes most of the advantage: the detached variant reaches 5.82\%, close to the cross-attention variants.

We next combine a shared softmax with reuse of the video expert's key and value projections (ablation a+b in Table~\ref{tab:8_archs_wams}). This variant achieves an OOD success rate of 12.8\%, approaching the 14.1\% of Self-Attention. 
With both changes enabled, each action query allocates attention across action and video tokens under a common normalization while reading video features through the video expert's own projections. These results motivate two hypotheses for weak OOD performance after supervised fine-tuning (SFT): action queries may assign poorly calibrated scores to video keys, or the policy may struggle to extract task-relevant information from the video features it reads. To investigate these possibilities, we next examine what action queries read from the video stream in models with stronger OOD performance.



\section{What the action stream reads}
\label{sec:read_for_action}

Across couplings, \cref{sec:reliance} showed that the advantage of Self-Attention depends on the action loss shaping the video keys and values it reads.
Pretraining raises OOD success further, from 14.1\% to 23.0\% and 26.0\%, without changing what probes decode from the video stream (\cref{tab:repr_pretrain}).
We now ask what the action stream reads, how this changes with pretraining, and whether the advantage of pretraining resides in the video stream or in the action stream. 
Inspired by results from RegisterWAM~\citep{registeracting}, we hypothesize that the visual information accessible to the action is likely low-dimensional, and that such information cannot be adequately captured by generalizable representations (e.g., the five-probe task). 

We compare three self-attention models: Self-Attention, Robot-Pretrained and Robot+Human-Pretrained.
They have the same architecture and coupling, and differ only in the videos seen during pretraining (none, robot videos, or robot and human videos), so any difference in what the action stream reads comes from pretraining and not from the wiring.
We split the randomized episodes into two halves. We use the \emph{fit} half to estimate subspaces and train linear readouts, and the \emph{eval} half to compute all reported metrics. All three models use identical windows and noise samples, with $\sigma_v=\sigma_a=0.5$ unless stated otherwise.

\subsection{Definitions of read subspace in video}
\paragraph{The read vector.}
Under self-attention, the attention output of action token $i$ at layer $\ell$ decomposes into a part that comes from video keys and a part that comes from action keys. We call the former the \emph{read vector}, 
$
m_i^{\ell} \;=\; \sum_{j\in\mathcal{V}} \alpha_{ij}^{\ell}\, V_j^{\ell},
  \label{eq:readvec}
$
where $\alpha_{ij}^{\ell}$ are the joint-softmax weights and $V_j^{\ell}$ the values of the video stream; $m_i^{\ell}$ is everything action token $i$ receives from video at layer $\ell$.

\vspace{1mm}
\noindent \textbf{The read subspace.}
For each model and layer we run Principal Component Analysis (PCA)~\citep{pca} on the read vectors $\{m_i^{\ell}\}$ of the fit set, and let $R^{\ell}_k$ be the subspace spanned by the top $k$ principal directions, i.e.\ the $k$ directions along which the read vectors vary most.
To test whether $R^{\ell}_k$ carries what the action stream needs, we replace every read vector, in all layers, by
$m_i^{\ell}\!\leftarrow\!\mu^{\ell}+P_{R^{\ell}_k}(m_i^{\ell}-\mu^{\ell})$,
where $\mu^{\ell}$ is the mean read vector of layer $\ell$ on the fit set and $P_{R^{\ell}_k}$ is the orthogonal projection onto $R^{\ell}_k$.
In other words, we keep only the part of each read vector that lies in $R^{\ell}_k$ (measured from the mean) and discard the rest.
We then measure the \emph{recovery}
\begin{equation}
  \mathrm{rec} \;=\;
  \frac{\mathrm{NMSE}_{\text{cut}}-\mathrm{NMSE}_{\text{keep}}}
       {\mathrm{NMSE}_{\text{cut}}-\mathrm{NMSE}_{\text{full}}},
  \label{eq:rec}
\end{equation}
where $\mathrm{NMSE}$ is the normalised flow-matching error of the action prediction, \emph{full} is the unmodified model and \emph{cut} the model with action-to-video attention disabled.
A recovery of 1 is as good as full video, 0 as bad as no video.
As a control we keep a random subspace of the same rank.

\begin{table}[t]
  \centering
  \small
  \setlength{\tabcolsep}{3.2pt}
  \caption{\textbf{Action performance and principal directions of the read vectors} for three self-attention models.
  Success is OOD success (\%);
  NMSE is normalized action flow-matching error on randomized evaluation windows (lower is better).
  rec@$k$ is recovery (\cref{eq:rec}) when only the top $k$ principal directions are retained in every layer: 1 matches full video access and 0 matches no video access.
  Rand. uses a random rank-16 subspace;
  Dim. is the effective dimension averaged over layers. Bold means better.
  }
  \label{tab:read}
  \resizebox{\linewidth}{!}{%
  \begin{tabular}{@{}lcccccc@{}}
    \toprule
    Model & Success & NMSE & rec@8 & rec@16 & Rand. & Dim. \\
    \midrule
    Self-Attention         & 14.1 & 0.0440 & 0.91 & 0.97 & 0.08    & 30.5 \\
    Robot-Pretrained       & 23.0 & 0.0094 &\textbf{ 0.96} & \textbf{0.99} & \textbf{0.28}    & 32.7 \\
    Robot+Human-Pretrained & \textbf{26.0 }& \textbf{0.0073} & 0.91 & 0.97 & $-$0.05 & \textbf{37.5} \\
    \bottomrule
  \end{tabular}}
\end{table}

\subsection{What do we get from the subspace?}
\paragraph{The read is low-dimensional.}
Keeping eight directions per layer recovers 0.91, 0.96 and 0.91 of the benefit of video for Self-Attention, Robot-Pretrained and Robot+Human-Pretrained, and sixteen directions recover 0.97, 0.99 and 0.97, against at most 0.28 for random subspaces of the same rank (\cref{tab:read}).
To test whether these directions transfer across scenes, we estimated 32 directions per layer from in-distribution windows and applied the same directions to windows from randomized episodes. Across the three models, these directions still recovered 96--99\% of the benefit of full video access. 
The effective dimension of the video subspace used for action prediction increased from 30.5 in Self-Attention to 32.7 in Robot-Pretrained and 37.5 in Robot+Human-Pretrained (\cref{tab:read}). 
These results support our initial hypothesis that the action stream reads from a low-dimensional visual subspace. We next examine what information it extracts for OOD control.

\subsection{Locating the benefit of pretraining}
\label{sec:stitching}
\paragraph{Stitching: pretraining is teaching the action backbone to track video.}
Probes decode the same content from the video streams of Self-Attention, Robot-Pretrained and Robot+Human-Pretrained (\cref{tab:repr_pretrain}), yet their OOD action errors differ manifold.
To locate the advantage, we stitch the video stream of one model to the action stream of another.
A per-layer $3\times 3$ linear map translates the video keys and values before the action queries read them; we evaluate it without training (zero-shot) and after a single AdamW step on 50 in-distribution windows (one-shot), on 5000 randomized windows at $\sigma_a=0.5$.
\Cref{tab:stitch} shows that the choice of action stream affects OOD error. 
Read by the action stream of Robot+Human-Pretrained, the video stream of Self-Attention gives 0.038, that of Self-Attention itself is 0.043, 
showing that replacing the Self-Attention action stream with the Robot+Human-Pretrained action stream lowers OOD action error. 
Meanwhile, Robot-Pretrained also can get 0.038 in Robot+Human-Pretrained video, 0.045 in Self-Attention video. 
%
We could conclude that, pretrained models and un-pretrained models don't have a huge gap in representation quality, but pretrained action streams are able to understand visual representation from un-pretrained ones. 
Our results suggest that pretraining helps the action stream select visual information relevant to control. 
Section~\ref{sec:pretrain_motion_regions} examines which visual features the action stream relies on to predict actions.
%

\begin{figure}[t]
\centering
\includegraphics[width=0.9\linewidth]{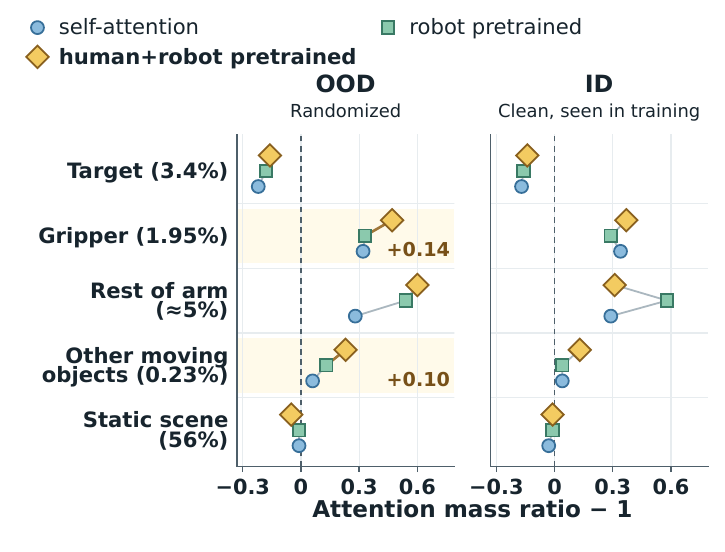}
\caption{\textbf{Regional action-to-video attention in ID and OOD scenes} for Self-Attention, Robot-Pretrained, and Robot+Human-Pretrained. Each value is the region's attention share divided by its token share, minus 1: zero denotes uniform attention, positive values denote enrichment, and negative values denote depletion. Parentheses denote OOD token shares. Pretraining shifts attention toward the robot and other moving objects.}
\label{fig:attention_regions}
\end{figure}

\subsection{Pretraining towards motion-relevant regions}
\label{sec:pretrain_motion_regions}
Based on Section~\ref{sec:stitching}, we further measure attention \emph{enrichment}, the attention mass on a region divided by the region's share of the video tokens (1 = uniform), on randomized windows. As stated in Figure~\ref{fig:attention_regions}, it is highest on the gripper and on the rest of the arm, and below one on the target object (0.78--0.84$\times$) in all three models.
With pretraining, the action stream looks more at the robot and at other moving objects, monotonically from Self-Attention to Robot-Pretrained to Robot+Human-Pretrained: on the gripper 1.32, 1.33, 1.47$\times$, on the rest of the arm 1.28, 1.54, 1.60$\times$, and on other moving objects 1.06, 1.13, 1.23$\times$, while the static background falls to 0.95$\times$ for Robot+Human-Pretrained. Appendix~\ref{supp:success_stitching} also sees a consistent trendency with NMSE.



\begin{table}[t]
  \centering
  \small
  \setlength{\tabcolsep}{3pt}
  \caption{\textbf{Cross-model stitching.} Entries report OOD action NMSE ($\sigma_a=0.5$) after one alignment step, with the video-stream source in rows and the action-stream source in columns; lower is better. 
  Bold diagonal entries are the unmodified models. 
  Shaded cells match or beat Self-Attention (0.043); darker is lower.
  }
  \label{tab:stitch}
  \begin{tabular}{@{}lccc}
    \toprule
    Video \textbackslash\ Action & \begin{tabular}[c]{@{}c@{}}Self-\\Attention\end{tabular} & \begin{tabular}[c]{@{}c@{}}Robot-\\Pretrained\end{tabular} & \begin{tabular}[c]{@{}c@{}}Robot+Human-\\Pretrained\end{tabular} \\
    \midrule
    Self-Attention   & \textbf{0.043} & \cellcolor{tablowblue!18}0.045 & \cellcolor{tablowblue!35}0.038 \\
    Robot-Pretrained  & 0.164 & \cellcolor{tablowblue!80}\textbf{0.0092} & \cellcolor{tablowblue!60}0.012 \\
    Robot+Human-Pretrained & 0.168 & \cellcolor{tablowblue!35}0.038 & \cellcolor{tablowblue}\textbf{0.0075} \\
    \midrule
    video cut & 0.219 & 0.278 & 0.112 \\
    \bottomrule
  \end{tabular}
\end{table}


\section{A forward-pass signature: Action Attention Dispersion}
\label{sec:aad}
%
Sections~\ref{sec:repr_probe} and~\ref{sec:read_for_action} suggest that OOD generalization is not directly determined by representation quality. The results from pretrained models further indicate that their generalization benefits cannot be explained by improved visual representations. Instead, Section~\ref{sec:read_for_action} shows that action prediction primarily relies on motion-relevant robot regions, while pretraining helps the action stream effectively utilize previously unseen visual representations.
Motivated by these observations, we hypothesize that the ability to leverage cross-frame attention is a key factor in OOD generalization. We therefore seek a metric that quantifies this ability independently of representation quality, particularly when the model encounters previously unseen (OOD) visual representations.

\begin{figure*}[t]
  \centering
  \includegraphics[width=\textwidth]{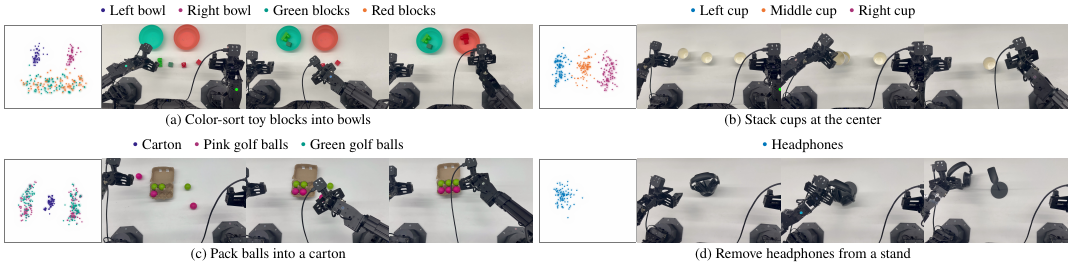}
  \caption{\textbf{Four real-world manipulation tasks.} Each panel shows the distribution of initial object positions across demonstrations (left), followed by snapshots of task progression: (a) sorting toy blocks into bowls of the corresponding color; (b) stacking three cups at the center; (c) packing dispersed pink and green golf balls into a carton; (d) removing headphones from a stand and placing them on the table. 
  Each scatter plot on the left shows the distribution of object positions in the real-world experiments.
  }
  \label{fig:real_tasks}
\end{figure*}

\vspace{1mm}
\noindent \textbf{Action Attention Dispersion Definition.} 
Let $p_\ell(k)$ be the attention distribution of an action token over the $K=360$ video tokens in layer $\ell$, based on OpenWAM~\citep{openwam}, their input for one frame is 120 and attention window is 3. and let $\mathcal{H}$ be its Shannon entropy in nats~\citep{entropy}, and $\mathcal{H}_\ell$ is averaged over action tokens, attention heads in layer $\ell$. 
The key set is the same for both families, so $\mathcal{H}_\ell$ is directly comparable across them.
We normalise by the maximum entropy, $\hat{\mathcal{H}}_\ell=\mathcal{H}_\ell/\ln K\in[0,1]$, so that 1 corresponds to uniform attention over all video tokens.
Grouping the keys by latent frame $f$, the chain rule gives
\begin{equation}
  \mathcal{H}_\ell \;=\;
  \underbrace{\mathcal{H}\!\big(p_\ell(f)\big)}_{\text{across frames}}
  \;+\;
  \underbrace{\sum_{f} p_\ell(f)\, \mathcal{H}\!\big(p_\ell(k \mid f)\big)}_{\text{within frame}},
  \label{eq:aad-chain}
\end{equation}
so $\mathcal{H}_\ell$ accounts both for how attention is divided between frames and for how it is spread spatially inside each frame.
We summarise a model by the mean and the across-layer variance of $\hat{\mathcal{H}}_\ell$,
\begin{equation}
  \mu = \frac{1}{L}\sum_{\ell=1}^{L}\hat{\mathcal{H}}_\ell,
  \qquad
  s^2 = \frac{1}{L-1}\sum_{\ell=1}^{L}\big(\hat{\mathcal{H}}_\ell-\mu\big)^2,
  \label{eq:aad-moments}
\end{equation}
and define the \emph{Action Attention Dispersion}
\begin{equation}
  \mathrm{AAD}_\lambda \;=\; \mu \;-\; \lambda\, s^2 .
  \label{eq:aad}
\end{equation}
The first term is the average dispersion; the second penalises models whose attention is broad in some layers and sharply peaked in others.
We use $\lambda=1$ throughout.
$\mathrm{AAD}$ uses no success-rate information and no ablated forward passes. Appendix~\ref{sec:supp_aad} provides further analysis of how AAD arises in Self-Attention.

\begin{table}[t]
  \centering
  \footnotesize
  \setlength{\tabcolsep}{3pt}
  \caption{\textbf{Action Attention Dispersion and OOD success}
  on the randomized split.
  $\mu$ and $s^2$ are the mean and across-layer variance
  of the normalised attention entropy
  (\cref{eq:aad-moments}), displayed at the scales in the headers; AAD is computed from unscaled values using
  \cref{eq:aad}.
  Rows are sorted by OOD success.
  VG denotes a video backbone equivalent to the video-generation
  model backbone; Direct denotes the shared-$K,V$ variant.
  }
  \label{tab:action_attention_aad}
    \begin{tabular*}{\columnwidth}{@{\extracolsep{\fill}}lcccc@{}}
      \toprule
      Model
        & \shortstack{$\mu$\\($\times 10$)}
        & \shortstack{$s^2$\\($\times 100$)}
        & $\mathrm{AAD}$
        & \shortstack{OOD\\(\%)} \\
      \midrule
      Cross-Attention (VG)
        & 6.20 & 2.20 & \cellcolor{tablowblue!25}.598 &  4.56 \\
      Cross-Attention
        & 6.86 & 1.46 & \cellcolor{tablowblue!60}.671 &  4.84 \\
      Cross-Attention (Direct)
        & 7.90 & 0.78 & \cellcolor{tablowblue}.782 &  5.33 \\
      \midrule
      Self-Attention
        & 7.21 & 0.29 & \cellcolor{tablowblue!25}.718 &  14.1 \\
      Robot-Pretrained
        & 7.83 & 0.56 & \cellcolor{tablowblue!60}.777 &  23.0 \\
      Robot+Human-Pretrained
        & 7.98 & 0.82 & \cellcolor{tablowblue}.790 &  26.0 \\
      \bottomrule
    \end{tabular*}
\end{table}

\subsection{Results on simulation}
\Cref{tab:action_attention_aad} reports $\mathrm{AAD}$ next to the OOD success rate. 
Across the six models, $\mathrm{AAD}$ largely follows OOD success (Spearman $\rho=0.83$, $n=6$), and within each coupling family the two orderings coincide exactly.
The three cross-attention models have the lowest success: their $\mathrm{AAD}$ rises from .598 (Cross-Attention (VG)) to .671 (Cross-Attention) and .782 (Cross-Attention (Direct)), while OOD success stays between 4.56\% and 5.32\%.
Across the two families, the coupling sets the level of success: Cross-Attention (Direct) disperses its attention more than Self-Attention trained from scratch (.782 against .718), yet succeeds less than half as often (5.32\% against 14.1\%).
Within the self-attention family, pretraining spreads the attention further, raising $\mathrm{AAD}$ from .718 to .777 (robot) and .790 (robot+human), and OOD success rises with it, from 14.1\% to 23.0\% and 26.0\%.
This is consistent with \cref{sec:read_for_action}, where pretraining made the action stream read more of the robot and of the other moving objects.

\subsection{Real world experiment}
\textbf{Setup.} 
We collect demonstrations for four real-world manipulation tasks using a dual-arm Trossen ALOHA (Figure~\ref{fig:real_tasks}). We train three model variants that share the same self-attention architecture but differ in their pretraining.
We jointly train each model on all four datasets using four NVIDIA H200 GPUs. We follow the training strategy of OpenWAM~\citep{openwam}. 
Details of the real-world experiments, including the robot setup and per-task success rates of the three variants, are given in \cref{sec:supp_real}.
We characterize the distribution of initial object positions in the collected demonstrations and select a subset of episodes with placements that differ from those in the training data. We use this subset to compute AAD under distribution shift. 

Table~\ref{tab:realworld_aad} shows that the real-world results are broadly consistent with our simulation findings. Both pretrained models exhibit higher AAD than Self-Attention across all four tasks, with Robot+Human-Pretrained (average 0.817) achieving the highest AAD on two tasks and comparable values on the remaining two. These results suggest that pretraining consistently leads to more dispersed action-to-video attention, extending our observations from simulation to real-world manipulation.

\begin{table}[t]
    \centering
    \footnotesize
    \setlength{\tabcolsep}{3pt}
    \caption{\textbf{Action Attention Dispersion on four real-world tasks} for three self-attention models. Task groups (a)--(d) correspond to Figure~\ref{fig:real_tasks}.
    $\mu$ and $s^2$ are the mean and across-layer variance
    of normalized attention entropy, displayed at the indicated scales;
    AAD is $\mu-s^2$ using unscaled values.
    }
    \label{tab:realworld_aad}
    \resizebox{\columnwidth}{!}{%
        \begin{tabular}{clccc}
            \toprule
            \multicolumn{2}{c}{}
                & Self-Attention
                & Robot-Pretrained
                & Robot+Human-Pretrained \\
            \midrule

            \multirow{3}{*}{(a) Block sort}
                & \multicolumn{1}{!{\vrule width 0.6pt}l}{$\mu$ ($\times 10$)}
                & 7.68 & 8.12 & 8.35 \\
                & \multicolumn{1}{!{\vrule width 0.6pt}l}{$s^2$ ($\times 100$)}
                & 0.42 & 0.63 & 0.85 \\
                & \multicolumn{1}{!{\vrule width 0.6pt}l}{AAD}
                & \cellcolor{tablowblue!25}.764 & \cellcolor{tablowblue!60}.806 & \cellcolor{tablowblue}.827 \\
            \midrule

            \multirow{3}{*}{(b) Cup stack}
                & \multicolumn{1}{!{\vrule width 0.6pt}l}{$\mu$ ($\times 10$)}
                & 7.93 & 8.26 & 8.24 \\
                & \multicolumn{1}{!{\vrule width 0.6pt}l}{$s^2$ ($\times 100$)}
                & 0.35 & 0.91 & 0.72 \\
                & \multicolumn{1}{!{\vrule width 0.6pt}l}{AAD}
                & \cellcolor{tablowblue!25}.790 & \cellcolor{tablowblue}.817 & \cellcolor{tablowblue}.817 \\
            \midrule

            \multirow{3}{*}{(c) Ball pack}
                & \multicolumn{1}{!{\vrule width 0.6pt}l}{$\mu$ ($\times 10$)}
                & 7.72 & 8.08 & 8.01 \\
                & \multicolumn{1}{!{\vrule width 0.6pt}l}{$s^2$ ($\times 100$)}
                & 0.31 & 0.58 & 0.39 \\
                & \multicolumn{1}{!{\vrule width 0.6pt}l}{AAD}
                & \cellcolor{tablowblue!25}.769 & \cellcolor{tablowblue}.802 & \cellcolor{tablowblue!60}.797 \\
            \midrule

            \multirow{3}{*}{(d) Headphone unhang}
                & \multicolumn{1}{!{\vrule width 0.6pt}l}{$\mu$ ($\times 10$)}
                & 7.56 & 8.19 & 8.37 \\
                & \multicolumn{1}{!{\vrule width 0.6pt}l}{$s^2$ ($\times 100$)}
                & 1.31 & 0.67 & 0.78 \\
                & \multicolumn{1}{!{\vrule width 0.6pt}l}{AAD}
                & \cellcolor{tablowblue!25}.743 & \cellcolor{tablowblue!60}.812 & \cellcolor{tablowblue}.829 \\
            \bottomrule
        \end{tabular}%
    }
\end{table}

\section{Conclusion}
\label{sec:conclusion}

We examine whether world action models fail out of distribution because their video representations lack information needed for control or because the action stream underuses it.
Cross-Attention and its detached-gradient variant match or exceed Self-Attention on most probes yet succeed about one-third as often OOD.
Self-Attention generalises only when the action loss shapes the video keys and values that the action stream reads, and pretraining teaches the action stream to read more of them. The read stays low-dimensional but widens and shifts towards the robot and other moving objects.
Action Attention Dispersion turns these findings into a forward-pass signal that follows OOD success across models without rollouts.
Our study covers one video backbone and a few models, so whether these trends hold more broadly remains to be tested.
Our results suggest that generalizable WAMs need better video representations and policies that learn what to read from them. 

\section*{LLM Usage Statement}
We used OpenAI ChatGPT and Claude Code to assist with drafting, editing, and improving the clarity of the manuscript. It was used for language, presentation, code refinement, figure generation, experiments, and literature review. Research ideation and framework development were done without AI assistance. The authors reviewed and revised all AI-assisted content and take full responsibility for the final manuscript.

\bibliography{main}
\bibliographystyle{icml2027}

\clearpage
\appendix
\twocolumn[
  \begin{center}
    {\LARGE\bfseries Appendix}
  \end{center}
  \vskip 0.2in
]

\noindent This appendix is organised as follows.
\cref{sec:supp_impl} gives implementation and training details for the
WAM variants of \cref{tab:8_archs_wams}.
\cref{supp:success_stitching} reports rollout success for the cross-model stitching analysis in \cref{sec:stitching}.
\cref{sec:supp_aad} derives the entropy decompositions behind Action
Attention Dispersion in \cref{sec:aad}, explains why pretraining raises
the attention entropy, and reports per-task results.
\cref{sec:supp_real} documents the real-world setup, and
\cref{sec:supp_limit} discusses limitations and broader impact.

\section{Implementation details}
\label{sec:supp_impl}

\subsection{Model variants}
\label{sec:supp_variants}
We use the original OpenWAM model weights for Self-Attention, Robot-Pretrained, and Robot+Human-Pretrained. We train the remaining variants on RoboTwin~2.0 Clean following OpenWAM's Clean2Rand recipe~\citep{openwam}, with the shared settings in \cref{tab:supp_hparams}. All variants use the same direction of information flow between modalities. Action queries attend to video keys, and the video stream processes its tokens independently of the action stream. We evaluate out-of-distribution (OOD) success on RoboTwin~2.0 Randomized using 100 rollouts for each of the 50 tasks.

\begin{table}[t]
  \centering
  \small
  \caption{Shared training settings for the RoboTwin~2.0 Clean-to-Randomized experiments.}
  \label{tab:supp_hparams}
  \begin{tabular}{@{}ll@{}}
    \toprule
    Hyperparameter & Value \\
    \midrule
    Video backbone              & Wan2.2-TI2V-5B~\citep{wan2025} \\
    Paired layers $L$           & 30 \\
    Training data               & RoboTwin~2.0 Clean \\
    Action chunk length $H$     &  32\\
    Optimiser                   & AdamW \\
    Learning rate / schedule    & $1 \times 10^{-4}$ \\
    Global Batch size           &  256 \\
    Weight Decay & 0.01 \\
    Training steps              & 30,000 \\
    Optimizer momentum          & $\beta_1, \beta_2$ = 0.9, 0.95 \\
    Loss weights                &  $\lambda_v$ = 1.0, $\lambda_a$ = 1.0\\
    Denoising steps (inference) & 10 \\
    GPUs            & 4 x NVIDIA H200 \\
    Training time (hours)      &       18    \\
    Model precision & bfloat16\\
    \bottomrule
  \end{tabular}
\end{table}

\section{Rollout success after cross-model stitching}
\label{supp:success_stitching}
\Cref{tab:stitching_success} extends the action NMSE analysis in \cref{sec:stitching} to closed-loop rollouts on RoboTwin~2.0 Randomized. For each off-diagonal pair, we use the same one-step alignment of video keys and values as in the NMSE analysis before evaluating the stitched policy. Cutting the action stream's access to video reduces success to at most $0.2\%$ for all three action streams.

With the Self-Attention video stream held fixed, the Robot-Pretrained and Robot+Human-Pretrained action streams achieve $13.1\%$ and $14.3\%$ success, respectively, close to the unmodified Self-Attention model ($14.0\%$). Pairing the Self-Attention action stream with either pretrained video stream yields at most $1.8\%$ success. This asymmetry is consistent with the action NMSE results in \cref{tab:stitch} and suggests that pretraining helps the action stream use visual features from another model. Each pretrained action stream reaches its highest success rate with its own video stream.

\begin{table}[t]
  \centering
  \small
  \setlength{\tabcolsep}{2pt}
  \caption{\textbf{Cross-model stitching on RoboTwin~2.0 Randomized.}
  Entries report rollout success rates (\%). Rows and columns identify the video and action stream sources, respectively. Bold diagonal entries are the unmodified models. The final row disables action attention to video. Darker shading indicates higher success among entries that exceed the Self-Attention baseline.}
  \label{tab:stitching_success}
  \begin{tabular}{@{}lccc}
    \toprule
    Video \textbackslash\ Action & \begin{tabular}[c]{@{}c@{}}Self-\\Attention\end{tabular} & \begin{tabular}[c]{@{}c@{}}Robot-\\Pretrained\end{tabular} & \begin{tabular}[c]{@{}c@{}}Robot+Human-\\Pretrained\end{tabular} \\
    \midrule
    Self-Attention   & \textbf{14.0} & 13.1 & \cellcolor{tablowblue!35}14.3 \\
    Robot-Pretrained  & 1.8 & \cellcolor{tablowblue!80}\textbf{23.0} & \cellcolor{tablowblue!60}16.6 \\
    Robot+Human-Pretrained & 0.3 & 11.8 & \cellcolor{tablowblue}\textbf{26.0} \\
    \midrule
    Video cut & 0.2 & 0.0 & 0.1 \\
    \bottomrule
  \end{tabular}
\end{table}

\section{Additional Analysis of Action Attention Dispersion}
\label{sec:supp_aad}
This section derives the entropy decompositions behind Action Attention Dispersion (\cref{sec:aad}), uses them to explain why pretraining raises the attention entropy of the self-attention models, and reports per-task results.

\subsection{Entropy decompositions}
\label{sec:supp_aad_deriv}
Both decompositions we use follow from the grouping property of Shannon entropy~\citep{entropy}. 
Let $p$ be a distribution over a key set that is partitioned into groups $G_1,\dots,G_m$, let $q_j=\sum_{k\in G_j}p(k)$ be the mass of group $j$, and let $p(k\mid j)=p(k)/q_j$ for $k\in G_j$.
Substituting $p(k)=q_j\,p(k\mid j)$ into $\mathcal{H}(p)=-\sum_k p(k)\ln p(k)$ and using $\sum_{k\in G_j}p(k\mid j)=1$ gives
\begin{equation}
  \begin{aligned}
    \mathcal{H}(p)
    &= -\sum_{j} q_j\ln q_j - \sum_{j} q_j\!\sum_{k\in G_j} p(k\mid j)\ln p(k\mid j)\\
    &= \mathcal{H}(q) + \sum_{j} q_j\,\mathcal{H}\big(p(\cdot\mid j)\big).
  \end{aligned}
  \label{eq:supp_grouping}
\end{equation}


\begin{figure}[t]
    \centering
    \includegraphics[width=1.0\linewidth]{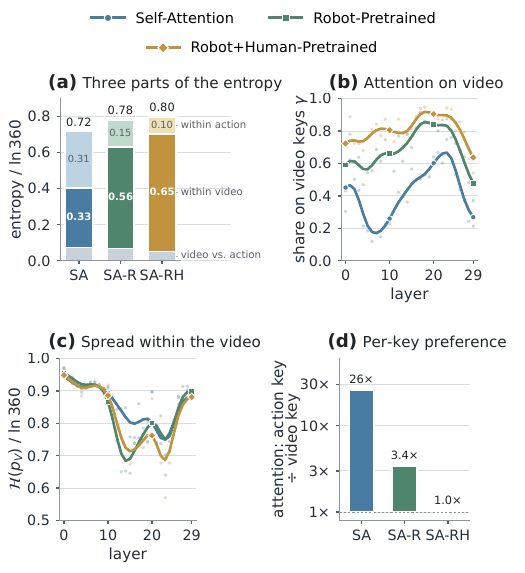}
    \caption{Attention allocation across model variants. (a) Entropy decomposed into contributions from allocation between video and action keys, spread within video keys, and spread within action keys. (b) Attention mass on video keys and (c) entropy within video keys across layers. (d) The per-key action-to-video attention ratio. SA, SA-R, and SA-RH denote Self-Attention, Robot-Pretrained, and Robot+Human-Pretrained, respectively.}
    \label{fig:aad_four_analysis}
\end{figure}

\paragraph{Video and action keys in joint self-attention.}
In the self-attention family, the action query applies one softmax jointly over the video keys and the
$K_A{=}32$ action keys (\cref{eq:jsa}), and the entropy reported in \cref{tab:action_attention_aad} is taken over all $K_V{+}K_A{=}392$ keys that the
query attends to. For a given action query, let $p(k)$ be the joint softmax weight assigned to key $k$, and let $\mathcal{V}$ denote the set of video keys. The video attention mass is $\gamma=\sum_{k\in\mathcal{V}}p(k)$, so the action keys receive mass $1-\gamma$.
Let $p_V$ and $p_A$ denote the attention distributions renormalised within the video and action keys, respectively, and let $h(\gamma)$ be the binary entropy. The joint attention entropy then decomposes as
\begin{equation}
  \mathcal{H} \;=\; \underbrace{h(\gamma)}_{\text{video vs.\ action}}
  \;+\; \underbrace{\gamma\,\mathcal{H}(p_V)}_{\text{within video}}
  \;+\; \underbrace{(1-\gamma)\,\mathcal{H}(p_A)}_{\text{within action}} ,
  \label{eq:aad-decomp}
\end{equation}

which we evaluate per action token and head and then average as in \cref{eq:aad-chain}.\footnote{For the joint models, the maximum of
$\mathcal{H}$ is $\ln 392$; we keep the main text's normalisation by $\ln 360$ so that both families share one
scale.} The within-action term is bounded by $\ln 32 \approx 3.47$ nats, far below $\ln 360 \approx 5.89$ nats, so the less
attention a query spends on the video keys, the lower its entropy, irrespective of how it spreads that attention over the
video.
\begin{table*}[t]
  \centering
  \small
  \setlength{\tabcolsep}{5pt}
  \renewcommand{\arraystretch}{1.2}
  \newcommand{\tabhl}[2]{{\setlength{\fboxsep}{2pt}\colorbox{#1}{\makebox[3em]{#2}}}}
  \caption{\textbf{Real-world rollout results.} SR is the success rate (\%). Progress is the average task progress (\%). Each split is evaluated with 50 trials. \emph{All} averages the splits of each task, and \emph{Overall} averages all splits of the four tasks. Shading marks the best SR and Progress in each row; bold marks the highest SR in each row.}
  \label{tab:supp_real_sr}
  \begin{tabular}{@{}llcccccc@{}}
    \toprule
    & & \multicolumn{2}{c}{Self-Attention} & \multicolumn{2}{c}{Robot-Pretrained} & \multicolumn{2}{c}{Robot+Human-Pretrained} \\
    \cmidrule(lr){3-4}\cmidrule(lr){5-6}\cmidrule(lr){7-8}
    Task & Split & SR & Progress & SR & Progress & SR & Progress \\
    \midrule
    (a) Block sort & Easy & 58.0 & 62.5 & 60.0 & 65.0 & \tabhl{tablowblue!60}{\textbf{64.0}} & \tabhl{tablowblue!60}{78.0} \\
      & Hard & 26.0 & 59.3 & 44.0 & 59.4 & \tabhl{tablowblue!60}{\textbf{56.0}} & \tabhl{tablowblue!60}{82.8} \\
      & OOD & 40.0 & 55.0 & 46.0 & 47.8 & \tabhl{tablowblue!60}{\textbf{60.0}} & \tabhl{tablowblue!60}{70.0} \\
    \cmidrule(l){2-8}
     & All & 41.3 & 58.9 & 50.0 & 57.4 & \tabhl{tablowblue!60}{\textbf{60.0}} & \tabhl{tablowblue!60}{76.9} \\
    \midrule
    (b) Cup stack & Easy & 48.0 & 57.5 & 74.0 & \tabhl{tablowblue!60}{95.0} & \tabhl{tablowblue!60}{\textbf{78.0}} & 87.5 \\
      & OOD & 22.0 & 50.0 & 44.0 & 70.0 & \tabhl{tablowblue!60}{\textbf{78.0}} & \tabhl{tablowblue!60}{95.0} \\
    \cmidrule(l){2-8}
     & All & 35.0 & 53.8 & 59.0 & 82.5 & \tabhl{tablowblue!60}{\textbf{78.0}} & \tabhl{tablowblue!60}{91.3} \\
    \midrule
    (c) Ball pack & Easy & 36.0 & 75.0 & 32.0 & 75.0 & \tabhl{tablowblue!60}{\textbf{66.0}} & \tabhl{tablowblue!60}{85.0} \\
      & Hard & 20.0 & 72.6 & 22.0 & 67.0 & \tabhl{tablowblue!60}{\textbf{48.0}} & \tabhl{tablowblue!60}{79.0} \\
      & OOD & 40.0 & 75.0 & 42.0 & \tabhl{tablowblue!60}{83.4} & \tabhl{tablowblue!60}{\textbf{44.0}} & 67.0 \\
    \cmidrule(l){2-8}
     & All & 32.0 & 74.2 & 32.0 & 75.1 & \tabhl{tablowblue!60}{\textbf{52.7}} & \tabhl{tablowblue!60}{77.0} \\
    \midrule
    (d) Headphone unhang & Easy & 0.0 & 14.3 & 0.0 & 21.4 & \tabhl{tablowblue!60}{\textbf{58.0}} & \tabhl{tablowblue!60}{71.4} \\
      & OOD & 2.0 & 4.3 & 44.0 & 60.0 & \tabhl{tablowblue!60}{\textbf{62.0}} & \tabhl{tablowblue!60}{70.0} \\
    \cmidrule(l){2-8}
     & All & 1.0 & 9.3 & 22.0 & 40.7 & \tabhl{tablowblue!60}{\textbf{60.0}} & \tabhl{tablowblue!60}{70.7} \\
    \midrule
    \multicolumn{2}{@{}l}{Overall} & 29.2 & 52.6 & 40.8 & 64.4 & \tabhl{tablowblue!60}{\textbf{61.4}} & \tabhl{tablowblue!60}{78.6} \\
    \bottomrule
  \end{tabular}
\end{table*}

\subsection{Why attention entropy rises after pretraining}

\begin{figure*}[t]
    \centering
    \includegraphics[width=1.0\linewidth]{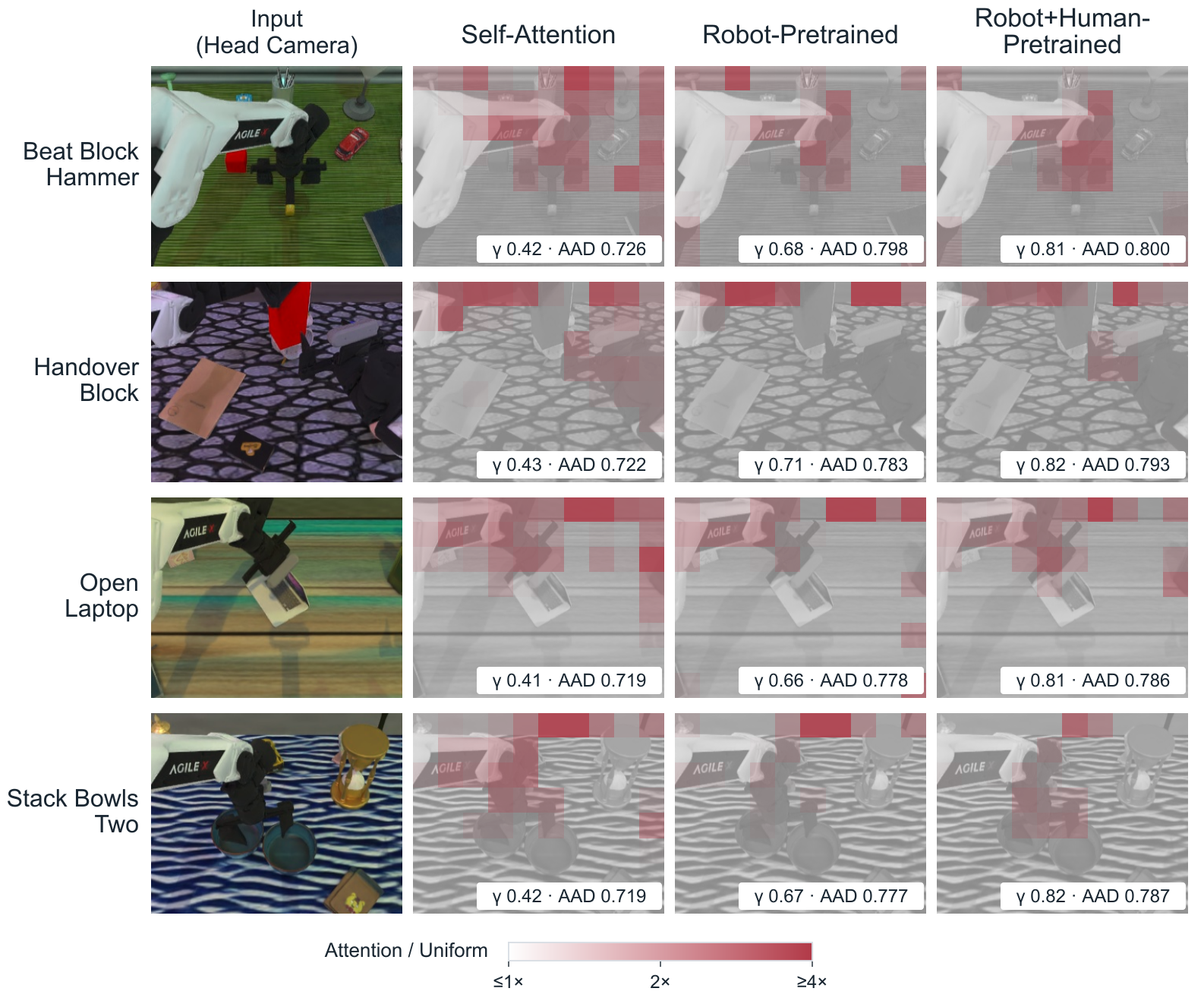}
    \caption{\textbf{Visualization of Action Attention Dispersion (AAD) across three self-attention models on RoboTwin~2.0 Randomized.} $\gamma$ denotes the total attention weight that an action query assigns to video keys. Red grid cells highlight video regions that receive high attention weights.}
    \label{fig:aad_vis}
\end{figure*}

Across randomized evaluation windows, the mean share of attention assigned
by action queries to video keys, $\gamma$, increases from $0.41$ for
Self-Attention to $0.81$ for Robot+Human-Pretrained
(Fig.~\ref{fig:aad_four_analysis}(b)). For each query, let $K_V$ and $K_A$
denote the numbers of video and action keys visible to that query under
the attention mask. The mean attention weight per key is therefore
$\gamma/K_V$ for video and $(1-\gamma)/K_A$ for action. By this measure,
Self-Attention strongly favours action keys, whereas
Robot+Human-Pretrained assigns nearly equal weight per key to the two
groups (Fig.~\ref{fig:aad_four_analysis}(d)). The normalized entropy
within video keys, $\mathcal{H}(p_V)/\ln K_V$, decreases slightly
(Figs.~\ref{fig:aad_four_analysis}(c) and~\ref{fig:aad_vis}), where $p_V$
is the attention distribution renormalized over video keys. In the
decomposition of \cref{eq:aad-decomp}, the higher video mass $\gamma$ increases the weighted
video entropy term $\gamma\mathcal{H}(p_V)$, accounting for the observed
rise in mean joint attention entropy $\mu$
(Fig.~\ref{fig:aad_four_analysis}(a)).

To identify what drives the shift in attention mass, let $s_{g,k}$ be the
logit for the $k$-th visible key in group $g\in\{V,A\}$, and let
$\bar{s}_g$ be the mean logit in that group. Define
$\operatorname{lse}(s_g)=\ln\sum_{k=1}^{K_g}\exp(s_{g,k})$ and
$\delta_g=\operatorname{lse}(s_g)-\bar{s}_g-\ln K_g$, which captures
the contribution of within-group logit variation. Under the shared
softmax, the log-odds of video attention mass for each query is
\begin{equation}
  \begin{aligned}
    \ln\frac{\gamma}{1-\gamma}
    &= \operatorname{lse}(s_V)-\operatorname{lse}(s_A) \\
    &= \underbrace{(\bar{s}_V-\bar{s}_A)}_{\text{mean-logit gap}}
     + \underbrace{(\delta_V-\delta_A)}_{\text{logit-spread gap}}
     + \underbrace{\ln\frac{K_V}{K_A}}_{\text{log key-count ratio}}.
  \end{aligned}
  \label{eq:aad-logodds}
\end{equation}
The three terms capture differences in mean logits, within-group logit variation, and the number of visible keys, respectively. Across matched action queries, all three models have 360 visible video
keys and 32 visible action keys, so the key-count term $\ln\frac{K_V}{K_A}$ is constant.
From Self-Attention to Robot+Human-Pretrained, the mean logit gap $\bar{s}_V-\bar{s}_A$ increases by $3.23$ nats, while the mean within-group variation difference $\delta_V-\delta_A$ decreases by
approximately $0.15$ nats. 
The increase in the mean-logit gap
accounts for most of the $3.08$-nat rise in mean video attention log-odds,
consistent with the observed increase in mean video attention mass across
queries from $0.41$ to $0.81$ (Fig.~\ref{fig:aad_four_analysis}(b)).

\begin{figure}[t]
    \centering
    \includegraphics[width=1.0\linewidth]{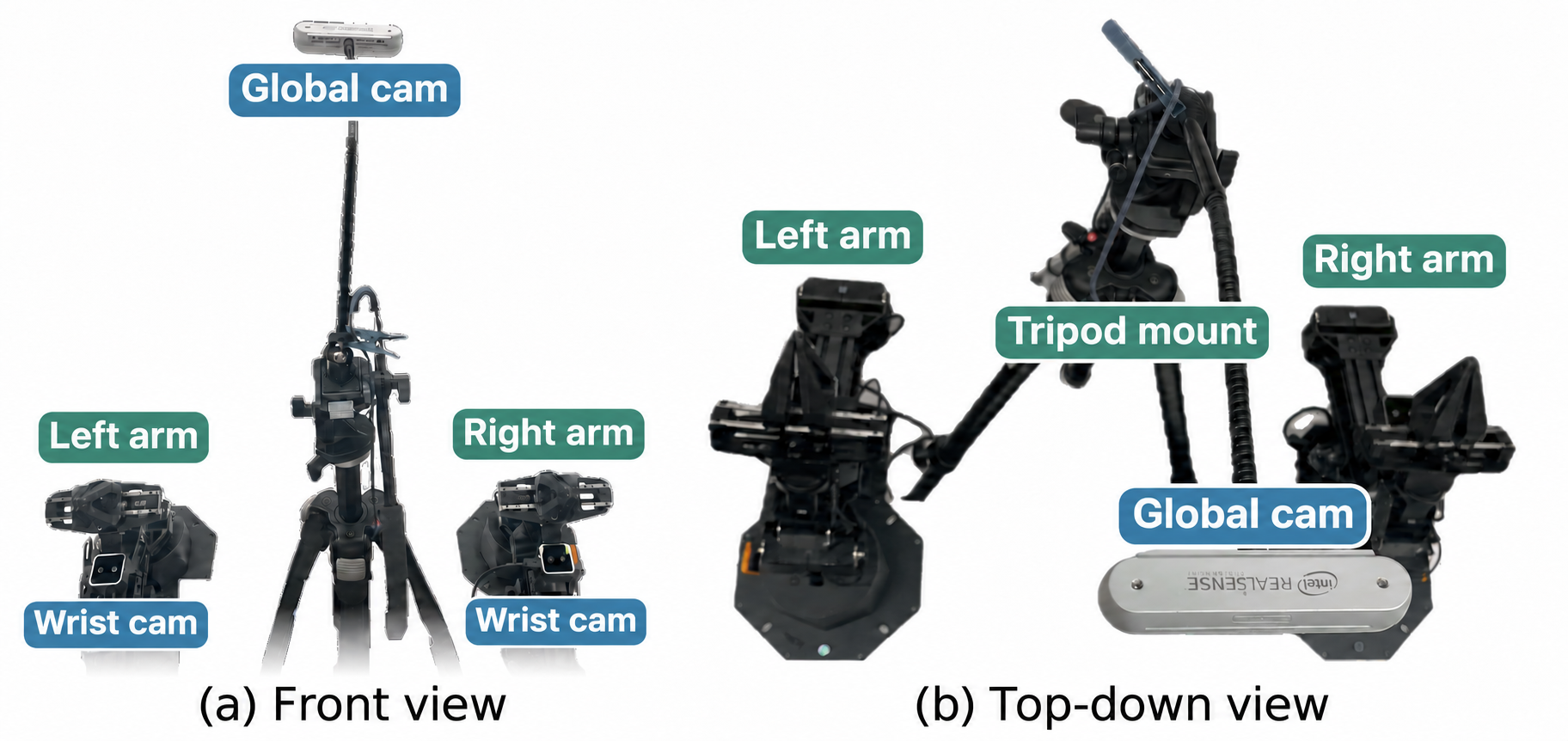}
    \caption{\textbf{Real-world robot setup.} Two views of the Trossen ALOHA platform showing the overhead and wrist cameras.}
    \label{fig:supp_robot_setup}
\end{figure}

\section{Real-world experiments}
\label{sec:supp_real}

\noindent\textbf{Hardware.}
We conduct real-robot experiments on a dual-arm Trossen ALOHA platform equipped with two ViperX~300~S follower arms~\citep{trossen_aloha_specs}. The operator teleoperates both arms using Meta Quest 3S controllers, with inverse kinematics (IK) mapping controller poses to arm joint commands. Each follower arm carries an Intel RealSense D405 wrist camera, and a tripod-mounted Intel RealSense D455 provides an overhead view (\cref{fig:supp_robot_setup}). The robot operates at a control frequency of 15~Hz.

\noindent\textbf{Tasks.}
We evaluate four manipulation tasks.
\textbf{(a) Block sorting.} The robot picks up two to four blocks arranged in front of a red bowl and a green bowl. It proceeds from left to right and places each block in the bowl of the corresponding colour.
\textbf{(b) Cup stacking.} The left gripper stacks the leftmost paper cup on the centre cup, and the right gripper then places the rightmost cup on the resulting stack.
\textbf{(c) Ball packing.} The robot picks up and places green balls in the three upper slots of an open carton and pink balls in the three lower slots.
\textbf{(d) Headphone removal.} The robot lifts the headphones off their stand and places them on the table.

\noindent \textbf{Out-of-distribution (OOD) evaluation.} We vary the objects and their appearance across the four tasks. For block sorting, we replace the original blocks with different red and green objects and retain the same colour-matching rule. For cup stacking, we use cups of different colours and add colour to the cup bottoms. For ball packing, we pre-fill some carton slots with balls of other colours while the robot continues to pick and place only green and pink balls. For headphone removal, we replace the original stand with a different, white stand.

\noindent \textbf{Data and fine-tuning.} We collect 78--85 demonstrations per task and sample the demonstration videos at 15 frames per second. We jointly fine-tune each model on the demonstrations from all four tasks for 40{,}000 optimisation steps, following the remaining optimisation settings in \cref{tab:supp_hparams}.

\noindent\textbf{Evaluation.} We evaluate all three self-attention variants in at least two settings (Easy and OOD), adding an extra Hard setting for the two more complex tasks, block sorting and ball packing. Each model is evaluated over 50 trials per task. We report two metrics: success rate as the primary measure and task progress as a secondary reference.

\cref{tab:supp_real_sr} summarizes the per-task rollout results across the three variants. Robot+Human-Pretrained achieves the highest success rate on all four tasks, reaching an overall average of 61.4\% compared with 40.8\% for Robot-Pretrained and 29.2\% for the scratch Self-Attention baseline. Under OOD settings, Robot+Human-Pretrained also achieves the highest success rate on all four tasks, which aligns with \cref{tab:realworld_aad}. Interestingly, in the main table, Robot-Pretrained slightly edges out Robot+Human-Pretrained on AAD (0.802 vs.\ 0.797), and here it similarly achieves the highest progress score on Ball Packing under OOD. This consistency suggests that AAD may serve as a reliable single-forward-pass indicator for OOD evaluation.


\section{Limitations and broader impact}
\label{sec:supp_limit}
Our study focuses on how world action model (WAM) architectures couple the video and action streams. We first compare two widely used designs, self-attention and cross-attention. Our results suggest that the out-of-distribution (OOD) performance gap is more closely tied to how the action stream uses video representations than to the representation quality measured by our probes. These probes measure what can be decoded for a set of downstream tasks, leaving open whether the video stream encodes additional information that transfers across settings.

We then examine the effect of pretraining within a fixed self-attention architecture. Our analysis identifies low-dimensional subspaces through which the action stream accesses video representations and characterises how these subspaces change with pretraining. Given the diversity of self-attention designs in existing WAMs, further work is needed to establish how broadly these findings apply.

\end{document}